%% file: root.tex
\pdfoutput=1 % arXiv: force PDFLaTeX output
\documentclass[letterpaper, 10 pt, conference]{ieeeconf}  % Comment this line out if you need a4paper

\IEEEoverridecommandlockouts                              % This command is only needed if 
\usepackage[T1]{fontenc}

\usepackage{graphicx}
\usepackage{xspace}
\usepackage{amsmath,amssymb}
\usepackage{booktabs}
\usepackage{multirow}
\usepackage{tabularx}

\let\labelindent\relax
\usepackage{enumitem}

\usepackage{xcolor}
\usepackage{cite}

\newcommand{\DAPR}{DAP-R\textsuperscript{2}\xspace}

\title{\LARGE \bf
DAP-R\textsuperscript{2}: Autoregressive Driving Policies via Reinforcement Learning and Test-Time Reflection
}
\author{%
\authorblockN{Bin Zhang$^{1}$, Ruixun Liu$^{1,3}$, Bowen Ye$^{1,4}$, Hang Zhao$^{1,2}$\thanks{Corresponding author: hangzhao@mail.tsinghua.edu.cn}}\\
\authorblockA{$^{1}$Shanghai Qi Zhi Institute\\
$^{2}$IIIS, Tsinghua University\\
$^{3}$Peking University\\
$^{4}$Shanghai Jiao Tong University}\\
}

\begin{document}

\maketitle
\thispagestyle{empty}
\pagestyle{empty}

% -----------------------------------------------------------------------------
\begin{abstract}
\input{Sections/00_abstract}

\end{abstract}

\section{Introduction}
\input{Sections/01_introduction}

\section{Related Work}
\input{Sections/02_related_work}

\section{Method}
\input{Sections/03_method}

\section{Experiments}
\input{Sections/04_experiments}

% \section{Limitations}
% \label{sec:limitations}
% \input{Sections/05_limitation}

\section{Conclusion and Limitations}
\input{Sections/06_conclusion}

% \appendix
% \input{Sections/Appendex_A}
% \input{Sections/Appendex_B}

{\small
\bibliographystyle{IEEEtran}
\bibliography{references}
}

\end{document}

%% file: Sections/00_abstract.tex
% Keep the abstract as a single paragraph (typically 4--6 sentences).
% Tip: state problem, approach, key results, and impact.
Autoregressive modeling has emerged as a scalable paradigm for autonomous driving planning; however, supervised token prediction alone induces a misalignment between open-loop imitation and closed-loop objectives. Revisiting autoregression from a policy learning perspective, we propose \DAPR, an autoregressive driving policy aligned with safety-critical closed-loop objectives via reinforcement learning and test-time reflection. \DAPR uses future BEV prediction for training-time dense supervision, while deploying an action-only rollout for high-throughput planning. We design a metric-aligned, critic-free reinforcement learning scheme for efficient policy optimization, along with a lightweight token-level risk reflection for action self-correction. \DAPR achieves a strong closed-loop performance of PDMS 94.0 on NAVSIM v1 and EPDMS 91.1 on NAVSIM v2, showing that discrete-token autoregression is not merely a scalable predictor but a natural policy substrate for reinforcement learning and reflection.

%% file: Sections/01_introduction.tex
% Suggested structure:
% 1) Problem + why it matters
% 2) Key challenges
% 3) Your idea (high level)
% 4) Contributions (bullets)
% 5) Paper organization

End-to-end autonomous driving has advanced rapidly by scaling models over large-scale driving data~\cite{Transfuser2023, WaymoTechReport2025,ScalingLawsEndtoEnd2025}. However, driving performance is ultimately determined by closed-loop objectives, such as collision avoidance, traffic-rule compliance, progress, and comfort, which are only indirectly captured by open-loop imitation losses~\cite{NuPlan2021,NAVSIM2024NeurIPS,Rethinking2023}. This misalignment is fundamental to learned planning models: a trajectory that is close to the logged future can still induce unsafe or low-progress behavior once rolled out in a closed-loop system~\cite{ChauffeurNet2019,Dagger2011}.

Autoregressive (AR) modeling with discrete tokens has emerged as a highly scalable paradigm for sequence learning, as evidenced by its strong scaling behavior in large language models~\cite{Scalinglaw2020Kaplan, Scalinglaw2020Brown}. Built on causal factorization and next-token prediction, this formulation offers a natural interface to the sequential decision-making and causal action decoding in embodied domains such as autonomous driving~\cite{DecisionTransforme2021}.
A prior work, Discrete Autoregressive Planner (DAP), introduced a fully discrete-token AR formulation that jointly forecasts bird's-eye-view (BEV) semantics and ego trajectories~\cite{DAP2026}. While DAP achieves state-of-the-art open-loop metrics and its closed-loop performance is competitive among lightweight models, it still treats autoregression primarily as supervised sequence prediction. Its causal decoding process, despite being inherently sequential, remains under-exploited as a true policy-learning mechanism for driving in complex environments.

In this work, we revisit autoregression from a policy learning perspective. Once ego motion is represented as physically interpretable action tokens, autoregressive decoding naturally defines a stochastic policy over a finite control vocabulary. Each decoding step exposes an action distribution, a rollout state, and alternative candidate tokens, making the model amenable to both trial-and-error optimization and test-time self-correction~\cite{Reflexion2023}. This elevates discrete-token autoregression from a scalable token predictor into a natural substrate for closed-loop policy optimization.

We instantiate this view in \DAPR, an autoregressive driving policy aligned with closed-loop driving objectives via reinforcement learning (RL) and test-time reflection. The system includes a perception frontend that maps multi-view image history into dense BEV semantic maps. During training, future BEV prediction is retained as co-supervision to improve scene representation, while at deployment, the system performs action-only rollout for high-throughput planning. The discrete-token policy is optimized using metric-aligned, critic-free RL with group-sampled rollouts~\cite{DeepSeekMath2024}. Furthermore, we introduce a lightweight token-level reflection that previews candidate actions through kinematic rollouts and BEV risk geometry, rejecting unsafe tokens before committing to an action. Our method achieves state-of-the-art performance on NAVSIM. Our contributions are threefold:

\begin{enumerate}[label=\arabic*., leftmargin=*]
    \item \textbf{Policy View of Autoregressive Planning:} We formulate autoregressive discrete-token prediction as a stochastic driving policy, exposing its natural synergy with RL and test-time reflection.
    
    \item \textbf{Efficient Closed-Loop Optimization:} We introduce a metric-aligned, critic-free reinforcement learning framework and a token-level reflection for risk-aware action self-correction.
    
    \item \textbf{State-of-the-Art Closed-Loop Performance:} We evaluate \DAPR on closed-loop benchmarks and achieve \textit{state-of-the-art} performance (e.g., 91.1 EPDMS on the NAVSIM v2 navtest benchmark) while maintaining low-latency inference (70 FPS for the planning module).
\end{enumerate}

%% file: Sections/02_related_work.tex
% Organize by themes (not paper-by-paper summaries).
% End with: how your method differs / what gap you address.
\textbf{Generative and Autoregressive Planning.} 
% regression, diffusion, generator-scorer, AR token planners
End-to-end driving models can be grouped by how they parameterize future behavior. 
Direct regression methods predict trajectories in one shot, enabling efficient inference but prone to mode collapse in interactive scenarios~\cite{Transfuser2023,UniAD2023,VAD2023}. 
Diffusion-based planners improve distributional expressiveness through iterative denoising, at the cost of increased sampling latency~\cite{CTG2023,DiffusionPlanning2025,DiffusionDrive2025,FlowDriving2025}. 
Generator--scorer frameworks separate proposal generation from trajectory evaluation, allowing safety- or rule-aware ranking but introducing additional evaluator design and inference overhead~\cite{HydraMDP2024,HydraMDP2025,DriveSuprim2026}. 
Autoregressive planners represent driving behavior as a sequence of tokens decoded causally~\cite{DAP2026,MotionLM2023,AutoVLA2025}, which demonstrate stronger scalability than other paradigms under a comparable resource budget~\cite{DriveVLA-W02026}. This formulation also exposes per-step action distributions, making it particularly suitable for policy optimization. 

\textbf{From Imitation to Closed-Loop Learning.}
% IL, offline RL/reward-guided IL, online/closed-loop RL, your metric-aligned critic-free GRPO
Most end-to-end driving models are trained with imitation learning (IL) on logged data, which is vulnerable to distribution shift and compounding errors during closed-loop execution~\cite{Rethinking2023,NuPlan2024,NAVSIM2025CORL}. 
To reduce this mismatch, prior work has explored offline RL~\cite{SAC2018,SAC-BC2023,HsO-VP}, reward-guided imitation~\cite{ChauffeurNet2019,MotionDiffuser2023}, and metric-aware objectives~\cite{UniAD2023,PLUTO2024,CLOVER2026} that better reflect closed-loop metrics. 
However, these methods are often constrained by static datasets or require learned critics or proposal evaluators, which can be difficult to stabilize in closed loop~\cite{CQL2020,CaRL2025}. Inspired by the group-relative optimization in language models~\cite{DeepSeekMath2024}, \DAPR evaluates sampled rollouts with \textit{comprehensive} metrics \textit{aligned} with closed-loop driving objectives and optimizes their relative advantages without explicit value estimation.

\textbf{Test-Time Refinement and Correction.}
% post-refinement, guided sampling, candidate ranking, token-level reflection
Test-time correction improves learned planners by refining or selecting predicted trajectories through iterative smoothing, consistency enforcement, or sanity checks~\cite{SafetyNet2022,CarPlanner2025,CorridorDrive2025}. 
Diffusion-based planners incorporate guided sampling or iterative denoising to steer trajectories toward desirable behaviors~\cite{CTG2023,DiffAD2025,ReflectiveVLA2026}. 
While effective, these approaches, operating on full trajectories, leave step-wise decisions only indirectly corrected. AR methods instead enable token-level revision via re-ranking or beam search mechanisms based on learned evaluators or feedback signals~\cite{Reflection-Window2025,CorrectionPlanner2026}. Building on this perspective, \DAPR performs reflection \textit{directly} on the autoregressive token distribution by previewing candidate tokens with \textit{lightweight} kinematic rollouts and BEV risk checks before committing them to the rollout. 

Compared with concurrent AR-based planners that also incorporate RL and test-time correction~\cite{CarPlanner2025,CorrectionPlanner2026}, \DAPR provides a more integrated token-policy framework that combines (i) rewards aligned with closed-loop driving metrics rather than sparse proxy objectives, (ii) critic-free reinforcement with step-wise credit assignment rather than trajectory-level scoring, and (iii) lightweight in-policy reflection during decoding rather than relying on post-hoc selectors or external modules. 
These choices enable \DAPR to optimize and refine decisions directly at the token level where actions are generated, exposing a natural synergy between discrete autoregressive policies, RL, and test-time reflection, and leading to strong closed-loop performance.

%% file: Sections/03_method.tex
\begin{figure*}[t]
    \centering
    \includegraphics[width=0.90\textwidth]{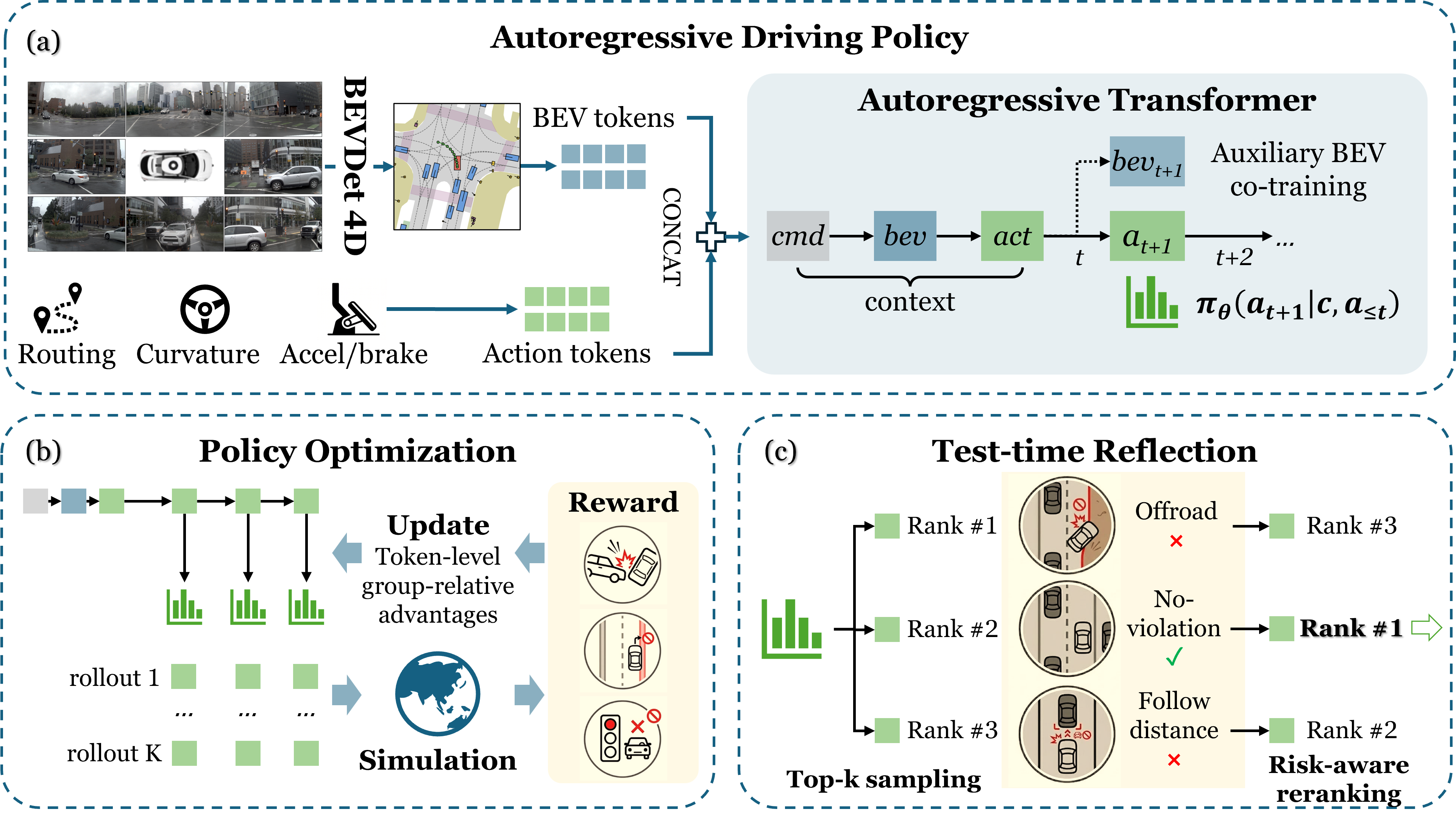}
    \caption{Overview of \DAPR. A unified framework for representation learning, policy optimization, and test-time reflection.
    (a) Autoregressive driving policy. Multi-view camera inputs are processed by a BEVDet-4D frontend and converted into discrete BEV tokens via VQ-VAE tokenization for static semantics and vector quantization for dynamic agents. A Transformer predicts future action tokens conditioned on command tokens (gray), BEV context tokens (blue), and past action tokens (green). An auxiliary BEV head offers dense supervision during training.
    (b) Policy optimization. The policy is optimized via RL in closed-loop simulation, using token-level group-relative advantages to update the policy. The reward function is aligned with closed-loop driving metrics.
    (c) Test-time reflection. Multiple candidate tokens are sampled at each decoding step and re-ranked based on a risk-aware preview to select the final action.}
    \label{fig:main_pipeline}
\end{figure*}

% Put the core technical content here.
% Common subsections to add (uncomment as needed):
% \subsection{Problem Setup}
% \subsection{Model / Policy}
% \subsection{Learning / Optimization}
% \subsection{Implementation Details}
We present \DAPR, an autoregressive driving policy that unifies representation learning, reinforcement learning, and test-time reflection at the discrete-token level (Figure~\ref{fig:main_pipeline}).
\DAPR learns an autoregressive policy using future scene prediction as dense supervision while retaining action-only rollout at deployment (Sec.~\ref{sec:ar_policy}).
It then optimizes the policy with metric-aligned, critic-free reinforcement learning and fine-grained credit assignment (Sec.~\ref{sec:rl}), and applies lightweight token-level reflection during causal decoding for test-time risk correction (Sec.~\ref{sec:reflection}).

\subsection{Discrete Autoregressive Driving Policy with BEV Co-training}
\label{sec:ar_policy}

\DAPR builds on the discrete-token autoregressive planner introduced in DAP~\cite{DAP2026}, while revisiting its scene representation. A perception frontend extracts static semantic maps and dynamic agents from the camera observations. We replace DAP's unified BEV rasterization with a hybrid approach: dynamic agents (e.g., vehicles, pedestrians) are encoded as quantized state-vector tokens to preserve kinematic information for temporal modeling, while static semantics (e.g., lanes, intersections) are retained as compact VQ-VAE~\cite{VQVAE2017} BEV tokens for efficient spatial representation. The ego trajectories are converted into curvature--acceleration pairs $(\kappa_t,u_t)$ by finite differences and then quantized into discrete-token sequences. Though we retain DAP's token interface and causal Transformer, we formulate it as a stochastic driving policy instead of solely a supervised token predictor. The input context consists of command condition tokens, static BEV tokens, followed by dynamic agent tokens and historical ego action tokens:
\[
    X_{\mathrm{ctx}}
    = [x_{\mathrm{cond}}, b^{\mathrm{static}}_{1:M}, b^{\mathrm{agent}}_{1:N}, 
       a_{-L+1},\ldots, a_0],
\]
where $a$ denotes the ego action tokens, $b^{\mathrm{static}}$ and $b^{\mathrm{agent}}$ denote the static BEV and dynamic agent tokens, respectively, $M$ is the number of static BEV tokens, $N$ is the number of dynamic agents, $L$ is the history length.

Given the tokenized context $X_{\mathrm{ctx}}$, \DAPR predicts future action token sequence $a_{1:H}$ according to
\begin{equation}
\label{eq:ar_factorization}
\pi_\theta(a_{1:H}\mid X_{\mathrm{ctx}})
=\prod_{t=1}^{H}\pi_\theta(a_t\mid X_{\mathrm{ctx}},a_{<t}),
\end{equation}
where each action token indexes a curvature--acceleration primitive $e(a_t)=(\kappa_t,u_t)$. The resulting token sequence can be decoded to a continuous trajectory via trapezoidal integration. This turns the planner into an executable policy and exposes per-step action probabilities for RL and reflection.

We keep future dynamic-agent prediction during training as dense co-supervision and optimize
\begin{equation}
\label{eq:sup_objective}
\mathcal{L}{\mathrm{sup}}
=\mathcal{L}{\mathrm{act}}^{CE}
+\lambda_{\mathrm{agent}}\mathcal{L}_{\mathrm{agent}}^{CE},
\end{equation}
where $\mathcal{L}_{\mathrm{act}}^{CE}$ is the cross-entropy loss over future action-token indices, $\mathcal{L}_{\mathrm{agent}}^{CE}$ is the cross-entropy loss for future dynamic-agent token prediction from the same hidden states, and $\lambda{\mathrm{agent}}$ balances the auxiliary agent prediction objective against the primary action prediction objective. Unlike DAP, future BEV tokens are used only for training and are omitted from rollout at deployment. This design preserves the benefit of dense future-scene supervision while yielding a low-latency, action-only decoding process preferable to the large-scale rollout generation in reinforcement learning.

\subsection{Metric-Aligned Critic-Free Reinforcement Learning}
\label{sec:rl}

The policy in Sec.~\ref{sec:ar_policy} gives direct access to token probabilities and enables fast rollout generation. We use this interface to optimize \DAPR with RL through three design choices tailored to executable driving: (1) reward aligned with closed-loop planning metrics, which avoids optimizing a proxy that disagrees with evaluation; (2) critic-free policy update, which avoids training a value network that must track a rapidly changing policy; and (3) control-aware rollout, where predicted actions are executed through a vehicle dynamics model and controller before computing rewards.

For each scene context $X_{\mathrm{ctx}}^i$, we sample $K$ action-token rollouts from the autoregressive policy,
\[
    a_{1:H}^{i,k}\sim \pi_{\theta_{\mathrm{old}}}(\cdot\mid X_{\mathrm{ctx}}^i),
    \qquad k=1,\ldots,K,
\]
decode them into reference trajectories, execute them through a vehicle dynamics model and controller, and evaluate the resulting executed trajectories in closed-loop simulation.

\textbf{Metric-aligned step reward.} Instead of scoring plans at the trajectory-level, we construct a dense token-level reward sequence whose components mirror the NAVSIM sub-metrics (e.g., collision, drivable area, progress). For fine-grained safety credit, we count BEV overlap areas between structured ego masks (e.g., front bumper, rear bumper, swept headway) and risk semantic maps (e.g., dynamic agents, non-drivable area), with different ego- and risk-masks penalizing overlaps with different severity level coefficients. For an overlap area $o_t$, we use the persistence-aware shaping
\begin{equation}
\label{eq:persistence_shaping}
\rho_t = \mathbf{1}^{\mathrm{enter}}_t o_t
+(1-\mathbf{1}^{\mathrm{enter}}_t)\big(\operatorname{ReLU}(o_t-o_{t-1}) + \alpha o_t\big),
\end{equation}
where $\mathbf{1}^{\mathrm{enter}}_t$ indicates the first entry into a violation overlap and $\alpha$ gives a smaller penalty to persistent overlaps. Thus newly occurring violations receive a large penalty, while an existing overlap is mainly penalized when it worsens. The total step reward is a weighted sum $r_t=\sum_{\ell}w_\ell r_{t,\ell}$ of terms aligned with NAVSIM EPDMS~\cite{NAVSIM2025CORL}, where ego progress offers a dense positive step reward and other terms act as penalties for safety, rule-violation, and comfort failures.

\textbf{Critic-free policy update.} Based on the token-level reward for each action step, we assign credit using group-relative return-to-go advantages. For each rollout $k$ and decoding step $t$,
\begin{equation}
\label{eq:group_relative_advantage}
G_t^{i,k} = \sum_{\tau=t}^{H} r_{\tau}^{i,k},
\qquad
\hat A_t^{i,k} = \frac{G_t^{i,k}-\mu_t^i}{\sigma_t^i+\epsilon},
\end{equation}
where $\mu_t^i$ and $\sigma_t^i$ are the mean and standard deviation of $\{G_t^{i,k}\}_{k=1}^{K}$ within the same scene $i$. 

The policy is updated with a clipped GRPO objective~\cite{DeepSeekMath2024}. Let $q_t^{i,k}$ denote the likelihood ratio between the current and behavior policy, the policy-gradient term is
\begin{equation}
\label{eq:grpo_objective}
\begin{split}
\mathcal{L}_{\mathrm{PG}} = -\mathbb{E}_{i,k,t} \Big[ \min \Big( q_t^{i,k}\hat{A}_t^{i,k}, \qquad \qquad \\
\operatorname{clip}(q_t^{i,k}, 1-\epsilon_{\mathrm{clip}}, 1+\epsilon_{\mathrm{clip}})\hat{A}_t^{i,k} \Big) \Big].
\end{split}
\end{equation}
We then augment the objective with an entropy term to encourage exploration, and a KL regularization toward a frozen reference policy $\pi_{\mathrm{ref}}$ initialized from the supervised model to preserve the imitation prior:
\begin{equation}
\label{eq:rl_objective}
\mathcal{L}_{\mathrm{RL}}
=\mathcal{L}_{\mathrm{PG}}
-\beta_{\mathrm{ent}}\mathbb{E}[\mathcal{H}(\pi_\theta)]
+\beta_{\mathrm{KL}}\mathbb{E}\big[
  D_{\mathrm{KL}}(\pi_\theta\,\|\,\pi_{\mathrm{ref}})\big].
\end{equation}

\textbf{Control-aware physical rollout.} Instead of directly evaluating the nominal trajectory obtained by ideal kinematic integration of the predicted action primitives, we pass each trajectory through a vehicle-control loop consisting of an LQR controller and a kinematic bicycle model, and compute rewards on the resulting executed trajectory. This exposes RL to downstream tracking errors and physical feasibility, thereby encouraging the policy to account for the vehicle's execution capabilities and optimize for closed-loop performance under realistic control constraints.

Overall, \DAPR obtains metric-aligned, step-wise and control-aware policy improvement using only sampled tokens and rollout rewards, avoiding the memory cost and instability of a learned BEV critic.

\subsection{Test-time Reflection}
\label{sec:reflection}
Though RL improves the policy's expected return, autoregressive rollout remains vulnerable to compounding errors over long horizons. Even a well-calibrated policy can occasionally sample a catastrophic action token due to stochastic decoding or out-of-distribution scene context. Given the strict safety requirements of autonomous driving, we introduce a test-time reflection mechanism for risk-aware action selection, \textit{without} using any post-hoc best-of-$N$ selection based on an external evaluator. The reflection in \DAPR denotes previewing and re-ranking action tokens under explicit geometric and physical safety constraints, rather than language-based cognitive self-reflection.

\textbf{Safety-augmented candidate pool.} 
At decoding step $t$, the policy first proposes a top-$K$ candidate set, which is then combined with a compact library of safety action primitives $\mathcal{A}_{\text{safe}}$ to form a hybrid candidate set: 
\begin{equation}
\label{eq:candidate_pool}
\mathcal{C}_t =
\operatorname{TopK}\!\left(
\pi_\theta(\cdot \mid X_{\mathrm{ctx}},a_{<t})
\right)
\cup \mathcal{A}_{\mathrm{safe}},
\end{equation}
where $\mathcal{A}_{\text{safe}}$ contains safety primitives (e.g., hard braking, evasive steering maneuvers) to ensure that critical collision-avoidance actions are always available in the candidate pool, even when such actions receive low policy probabilities under unexpected scene conditions.

\textbf{Risk-aware preview.} Each candidate token $a\in\mathcal{C}_t$ is mapped to ego pose via integration of its primitive $e(a)=(\kappa,u)$. Then the ego bounding box and its short-horizon swept headway are checked against non-drivable areas on semantic maps and static agent bounding boxes built from their state vectors. These checks are restricted to time-invariant layers without reliance on uncertain future prediction, serving to filter out fundamental failures. We further apply the Responsibility-Sensitive Safety (RSS) model~\cite{RSS2017} to enforce a safe following distance to a leading vehicle. All these checks are analytical and require no additional model inference.

\textbf{Candidate re-ranking.} The above checks define a token-level weighted sum of geometric risk cost
\begin{equation}
\label{eq:risk_cost}
C_t(a)=\lambda_{\mathrm{dac}}O_{\mathrm{dac}}(a)
+\lambda_{\mathrm{static}}O_{\mathrm{static}}(a)
+\lambda_{\mathrm{rss}}P_{\mathrm{rss}}(a),
\end{equation}
where $O_{\mathrm{dac}}(a)$ and $O_{\mathrm{static}}(a)$ are the overlap areas with non-drivable areas and static agents, respectively, and $P_{\mathrm{rss}}(a)$ is the penalty based on RSS unsafe following distance. The final action token to commit is selected by risk-aware re-ranking,
\begin{equation}
\label{eq:rerank_argmax}
a_t = \arg\max_{a \in \mathcal{C}_t} \left[ \frac{z(a)}{\tau} - C_t(a) \right],
\end{equation}
where $z(a)$ is the policy logit for candidate $a$ and $\tau$ is the decoding temperature.
The reflection is therefore a soft constraint layered on the learned token distribution: high-risk candidates are strongly down-weighted, while the safety set $\mathcal{A}_{\text{safe}}$ provides conservative fallbacks when needed. This procedure does not modify policy weights and adds little latency to the decoding pipeline while effectively suppressing unsafe local choices.

%% file: Sections/04_experiments.tex
% Common subsections to add (uncomment as needed):
% \subsection{Experimental Setup}
% \subsection{Baselines}
% \subsection{Metrics}
% \subsection{Results}
% \subsection{Ablations}
% \subsection{Limitations / Failure Cases}
\textbf{Experimental setup.} We evaluate \DAPR on the NAVSIM benchmark, reporting both PDMS and EPDMS~\cite{NAVSIM2024NeurIPS,NAVSIM2025CORL}. The perception frontend is implemented with BEVDet-4D~\cite{BEVDet4D2022} using a DINOv3 ViT-S+/16 (29M)~\cite{DINOv32025} backbone, which converts multi-view camera history into a structured BEV scene representation. The scene representation combines VQ-VAE tokens (1024-entry codebook) for semantic maps with vectorized tokens for surrounding agents, explicitly encoding their geometry and motion states. Ego trajectories are quantized into 1025 curvature-acceleration action tokens. The AR policy is parameterized by a 6-layer causal Transformer. During RL, we sample $24$ rollouts per scene for group-relative updates.

\subsection{Closed-Loop Results on NAVSIM}
\label{sec:navsim_results}

\begin{figure}[t]
  \centering
  % 上图：(a) NAVSIM v1 PDMS
  \begin{minipage}{0.80\linewidth}
    \centering
    \includegraphics[width=\linewidth]{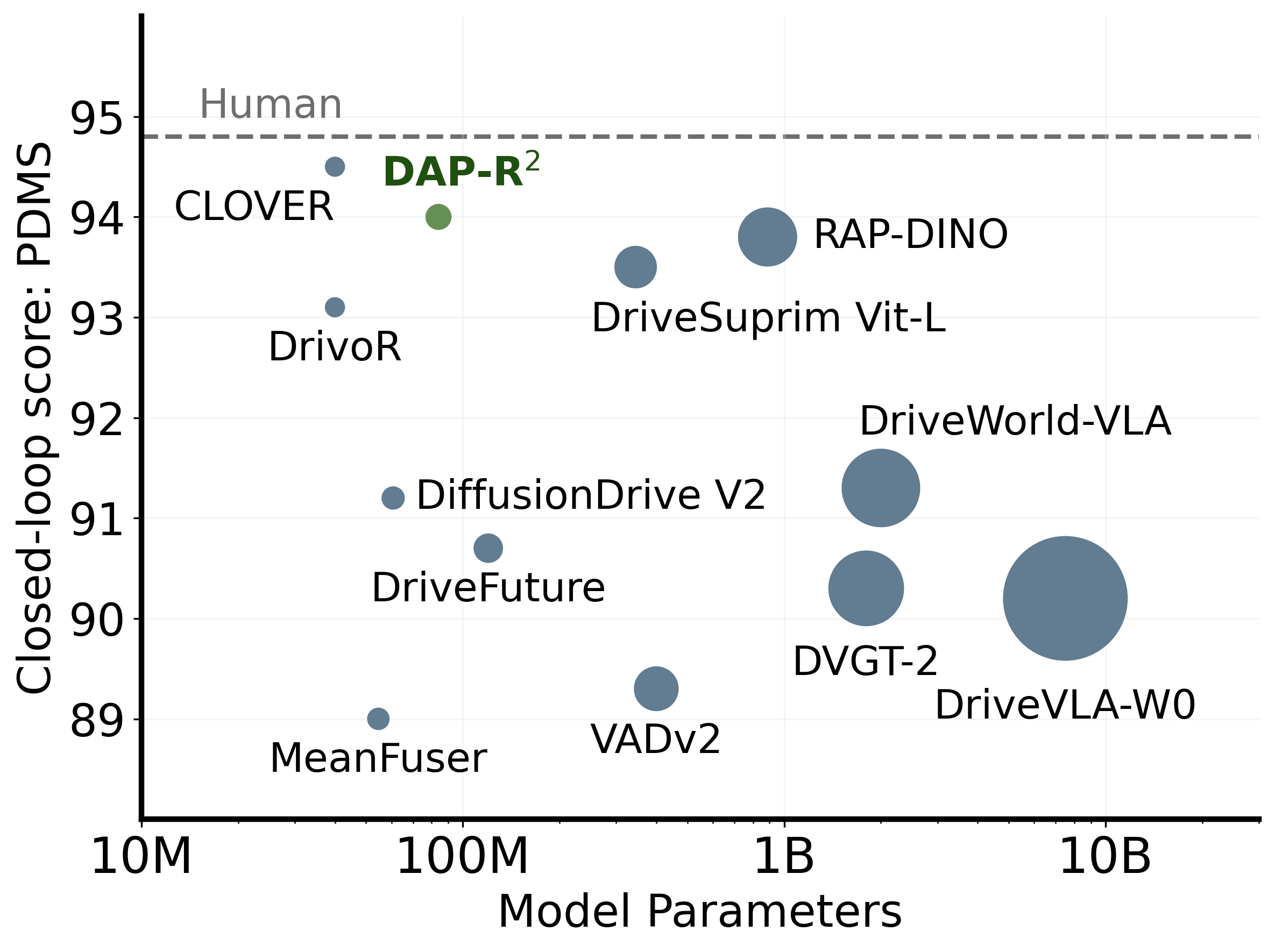}\\
    \vspace{2pt}
    \small\textbf{(a)} NAVSIM v1 PDMS
  \end{minipage}

  \vspace{0.8em} % 上下两张图之间的舒适间距

  % 下图：(b) NAVSIM v2 EPDMS
  \begin{minipage}{0.80\linewidth}
    \centering
    \includegraphics[width=\linewidth]{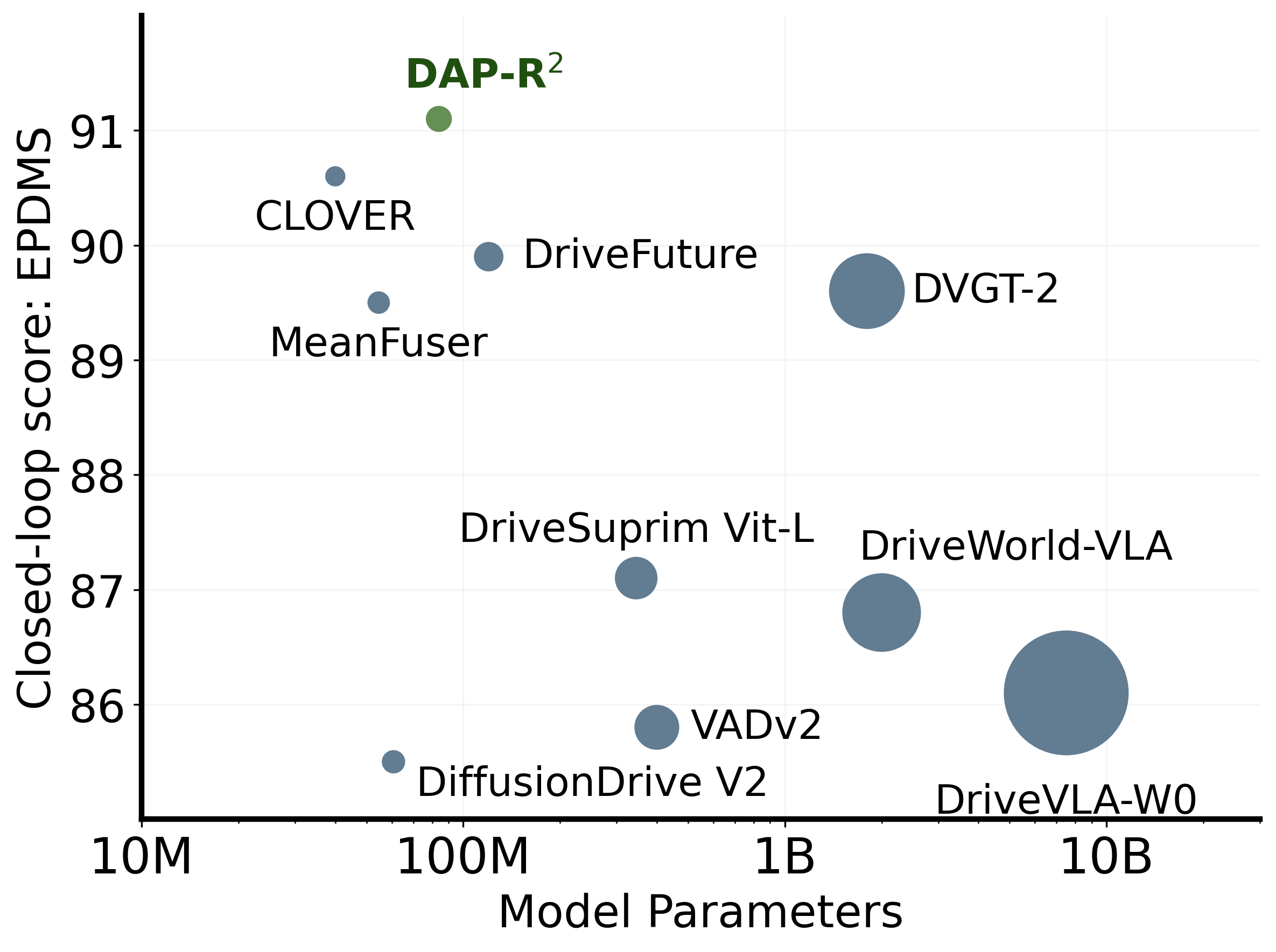}\\
    \vspace{2pt}
    \small\textbf{(b)} NAVSIM v2 EPDMS
  \end{minipage}

  \caption{Closed-loop performance versus model parameters trade-off. \DAPR occupies the top-left quadrant across both benchmarks: with a compact parameter profile, our AR policies match or outperform many large-scale planners.}
  \label{fig:model_comparison}
\end{figure}

Tables~\ref{tab:navsim_pdms} and~\ref{tab:navsim_epdms} report the scores of our \DAPR on NAVSIM v1 and v2, respectively. NAVSIM v1 reports the Planning-aware Driving Metric Score (PDMS) under a non-reactive-agent setting, while NAVSIM v2 reports Extended-PDMS (EPDMS) with reactive agents and additional safety and comfort metrics. For the methods in the literature, we only report results obtained using the official NAVSIM training set and without post-hoc best-of-$N$ selection based on the external evaluation metric, focusing on comparing the methods' internal decision quality under a common data regime. In addition, Figure~\ref{fig:model_comparison} visualizes the closed-loop performance and model parameter trade-off. 

\textbf{Results on NAVSIM v1 PDMS.}
\DAPR achieves 94.0 PDMS on NAVSIM v1, approaching the current best result of 94.5 from CLOVER~\cite{CLOVER2026}. Notably, \DAPR achieves the strongest safety performance, including the  NC, DAC and TTC, among all compared methods. The only substantial gap between \DAPR and CLOVER is in Ego Progress (89.5 vs. 91.7). Figure~\ref{fig:model_comparison} further shows that \DAPR maintains strong closed-loop performance with a relatively compact model compared with large-scale foundation-model-based planners.

\textbf{Results on NAVSIM v2 EPDMS.}
The advantage of \DAPR is more evident on NAVSIM v2, where reactive agents and additional sub-metrics make the benchmark more sensitive to closed-loop failures. \DAPR achieves 91.1 EPDMS, the best among all compared methods, including CLOVER. This result highlights the benefit of our metric-aligned RL and test-time reflection, which directly optimize and refine the policy according to closed-loop driving objectives, rather than relying solely on open-loop imitation.

Compared with the original DAP~\cite{DAP2026}, \DAPR uses the same 1025-entry action codebook, whose quantization error is 0.19m 5s-ADE. \DAPR achieves a 0.78m 5s-ADE under pure open-loop IL and improves closed-loop performance from 90.0 to 94.0 PDMS and from 85.6 to 91.1 EPDMS over the original DAP.

\input{Sections/Table_PDMS}
\input{Sections/Table_EPDMS}

\textbf{Results on NAVSIM v2 NavHard Two-Stage benchmark.} On this challenging benchmark, \DAPR achieves an EPDMS score of $48.5$. Among the methods using only the official NAVSIM training split without extra datasets, this result is on par with current leading methods like CLOVER~\cite{CLOVER2026} and DrivoR~\cite{DrivoR2026}, both of which achieve a score of $48.3$. 
\input{Sections/TABLE_NavHard}

\subsection{Ablation Study and Scaling Analysis}
\textbf{Module ablation.} Table~\ref{tab:ablation} evaluates the contribution of individual components through ablation. BEV co-training modestly improves imitation quality, while metric-aligned RL substantially improves closed-loop performance despite increasing open-loop ADE. Control-aware physical rollout provides an additional gain, and test-time reflection yields a particularly strong improvement from 87.2 to 92.1 PDMS with minimal change in ADE. Combining RL and reflection further achieves 94.0 PDMS and 91.1 EPDMS.

\textbf{Scaling analysis.} We study scaling along three dimensions in Table~\ref{tab:scaling}. Increasing the IL training data consistently improves ADE and PDMS. For RL training, increasing the GRPO group size improves PDMS up to 24 samples per group, after which the performance saturates. At test time, increasing the reflection budget from $K=1$ to $32$ substantially improves PDMS, while the planning module still runs at 70
frames per second, showing a favorable accuracy–latency trade-off. Further increasing $K$ brings no additional gain and reduces the throughput.

\textbf{Statistical stability.} 
We evaluate \DAPR across $3$ independent RL random-seed runs, yielding a consistent performance of $93.97 \pm 0.07$ PDMS and $91.07 \pm 0.11$ EPDMS. The results reported in Tables~\ref{tab:navsim_pdms}-\ref{tab:scaling} correspond to representative individual runs whose scores are closest to the multi-run mean. The minimal standard deviation confirms that \DAPR is statistically robust.

\input{Sections/Table_Ablations}

\input{Sections/Table_Scaling}

\subsection{Qualitative Results}

\begin{figure}[t]
    \centering
    \includegraphics[width=\linewidth]{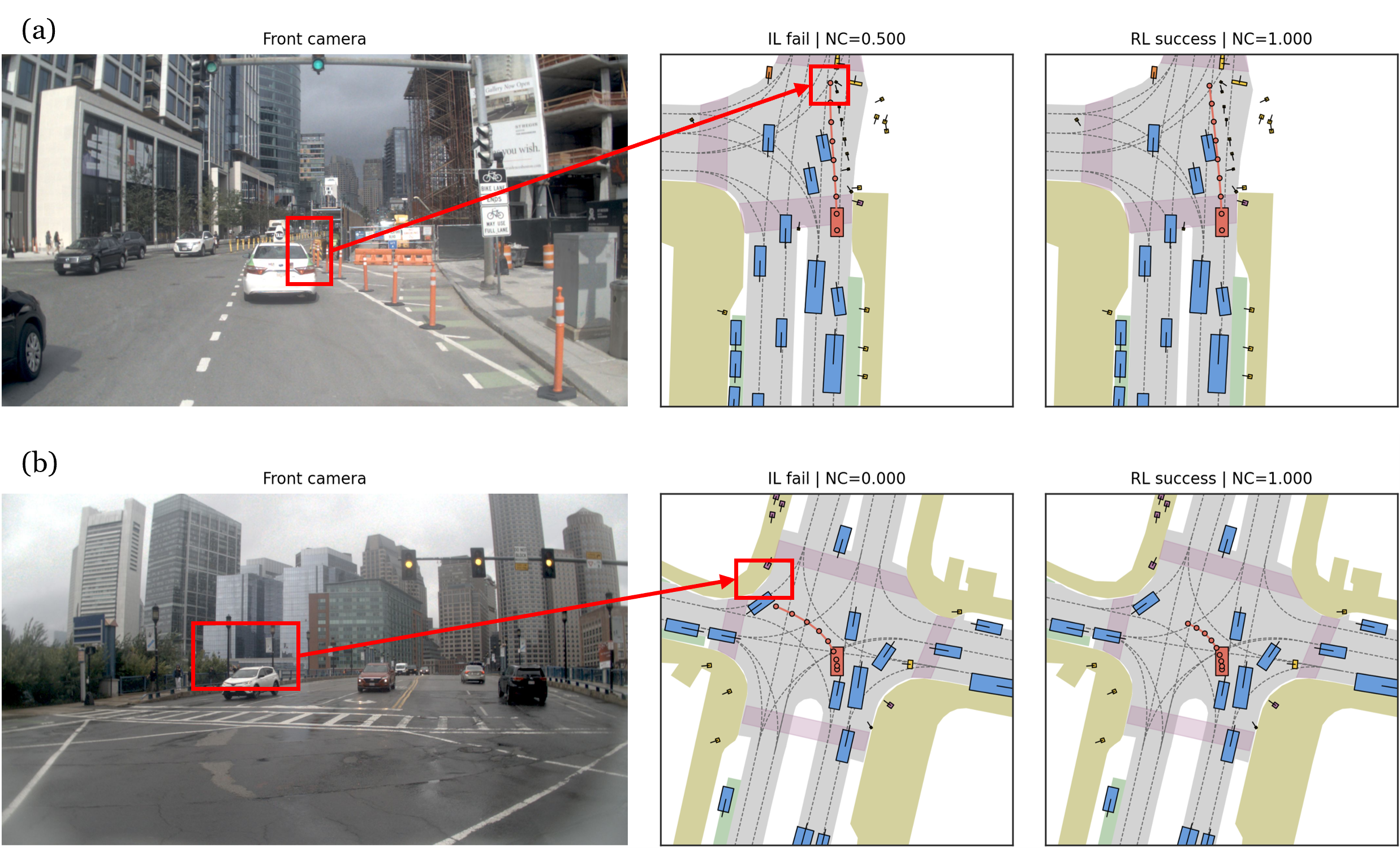}
    \caption{Qualitative result of \DAPR.
    Left: front-view camera image at $t=0$.
    Middle: failing IL BEV.
    Right: successful RL BEV.
    Both BEV panels are visualized in the ego-centric frame anchored at the ego pose at $t=0$ (red box), with the red curve showing the ego plan over the next $4$ seconds and blue boxes indicating surrounding agents at $t=4$ seconds.}
    \label{fig:qualitative}
\end{figure}

Figure~\ref{fig:qualitative} illustrates representative scenarios where the IL policy fails, and the \DAPR RL-policy passes safely. 
In the top scenario, the IL policy plans a trajectory that grazes the traffic cones within the right-side construction zone, while the RL policy maintains a safer clearance. 
In the bottom scenario, the IL policy makes an aggressive left turn without yielding to the white vehicle, whereas the RL policy learns to yield before proceeding. 
These examples highlight that the metric-aligned RL internalizes safety constraints and improves decision-making beyond imitation.

\subsection{Zero-Shot Generalization on HUGSIM}
We evaluate the zero-shot transfer of \DAPR on the photorealistic closed-loop HUGSIM benchmark~\cite{HUGSIM2026}'s nuScenes split without fine-tuning. As shown in Table~\ref{tab:hugsim_eval}, \DAPR achieves the top HD-Score of $38.7$ and exhibits superior performance under Extreme (X) difficult scenarios, achieving $22.1$ HD-Score and $37.6$ RC, confirming its generalizability across benchmarks and simulators.

\input{Sections/TABLE_HUGSIM}

%% file: Sections/Table_PDMS.tex
\begin{table*}[t]
\centering
\caption{Performance on the NAVSIM-v1 navtest benchmark. “C” denotes camera, and “L” denotes LiDAR. PDMS sub-metrics: no collisions (NC), drivable area compliance (DAC), time-to-collision (TTC), comfort (Comf.), and Ego Progress (EP).}
\label{tab:navsim_pdms}
\resizebox{\textwidth}{!}{
\begin{tabular}{l | c c c | c c | c c c | c}
\toprule
Method & Venue & Input & Params & NC$\uparrow$ & DAC$\uparrow$ & TTC$\uparrow$ & Comf.$\uparrow$ & EP$\uparrow$ & PDMS$\uparrow$ \\
\midrule
Human & - & - & - & 100 & 100 & 100 & 99.9 & 87.5 & 94.8 \\
MeanFuser~\cite{MeanFuser2026} & CVPR 2026 & C & 54.6M & 98.6 & 97.0 & 95.0 & \textbf{100} & 82.8 & 89.0 \\
VADv2~\cite{VADv22026} & ICLR 2026 & C & 400M & 98.3 & 97.4 & 95.7 & \textbf{100} & 82.3 & 89.3 \\
DriveVLA-W0~\cite{DriveVLA-W02026} & ICLR 2026 & C & 7.5B & 98.7 & 99.1 & 95.3 & 99.3 & 83.3 & 90.2 \\
DVGT-2~\cite{DVGT2026} & arXiv 2026 & C & 1.8B & 98.7 & 97.9 & 95.8 & \textbf{100} & 84.3 & 90.3 \\
DriveFuture~\cite{DriveFuture2026} & arXiv 2026 & C & 120M & 98.8 & 99.1 & 95.4 & \textbf{100} & 84.2 & 90.7 \\
DiffusionDrive V2~\cite{Diffusiondrivev22025} & arXiv 2025 & C+L & 60.7M & 98.3 & 97.9 & 94.8 & 99.9 & 87.5 & 91.2 \\
DriveWorld-VLA~\cite{DriveWorld-VLA2026} & ICLR 2026 & C & 2B & 99.1 & 98.2 & 96.1 & \textbf{100} & 85.9 & 91.3 \\
DrivoR~\cite{DrivoR2026} & CVPR 2026 & C & 40M & 98.9 & 98.3 & 96.2 & \textbf{100} & 89.1 & 93.1 \\
DriveSuprim Vit-L~\cite{DriveSuprim2026} & AAAI 2026 & C+L & 345M & 98.6 & 98.6 & 95.5 & \textbf{100} & 91.3 & 93.5 \\
RAP-DINO~\cite{RAP2026} & ICLR 2026 & C & 888M & 99.1 & 98.9 & 96.7 & \textbf{100} & 90.3 & 93.8 \\
CLOVER~\cite{CLOVER2026} & arXiv 2026 & C & 41M & 99.1 & 99.0 & 96.9 & \textbf{100} & \textbf{91.7} & \textbf{94.5} \\
\midrule
\textbf{\DAPR} (ours) & - & C & 84M & \textbf{99.2} & \textbf{99.5} & \textbf{98.7} & 99.5 & 89.5 & 94.0 \\
\bottomrule
\end{tabular}
}
\end{table*}

%% file: Sections/Table_EPDMS.tex
\begin{table*}[t]
\centering
\caption{Performance on the NAVSIM-v2 navtest benchmark. EPDMS additional sub-metrics: driving direction compliance (DDC), traffic light compliance (TLC), lane keeping (LK), history comfort (HC), and two-stage extended comfort (EC).}
\label{tab:navsim_epdms}
\resizebox{\textwidth}{!}{
\begin{tabular}{l | c c c c | c c c c c | c}
\toprule
Method & NC$\uparrow$ & DAC$\uparrow$ & DDC$\uparrow$ & TLC$\uparrow$ & EP$\uparrow$ & TTC$\uparrow$ & LK$\uparrow$ & HC$\uparrow$ & EC$\uparrow$ & EPDMS$\uparrow$ \\
\midrule
DiffusionDrive V2 & 97.7 & 96.6 & 99.2 & 99.8 & 88.9 & 97.2 & 96.0 & 97.8 & \textbf{91.0} & 85.5 \\
VADv2 & 98.0 & 98.3 & 99.4 & 99.8 & 87.1 & 96.8 & 95.2 & \textbf{98.3} & 88.1 & 85.8 \\
DriveVLA-W0 & 98.5 & 99.1 & 98.0 & 99.7 & 86.4 & 98.1 & 93.2 & 97.9 & 58.9 & 86.1 \\
DriveWorld-VLA & 98.6 & 99.1 & 99.6 & 99.8 & 87.4 & 97.9 & 97.0 & 97.8 & 78.6 & 86.8 \\
DriveSuprim Vit-L & 98.4 & 98.6 & 99.6 & 99.8 & \textbf{90.5} & 97.8 & 97.0 & \textbf{98.3} & 78.6 & 87.1 \\
MeanFuser & 98.3 & 97.2 & 99.6 & 99.8 & 87.6 & 97.4 & 97.3 & \textbf{98.3} & 88.2 & 89.5 \\
DVGT-2 & 98.7 & 97.9 & \textbf{99.7} & \textbf{99.9} & 87.9 & 98.0 & \textbf{98.2} & 98.2 & 77.0 & 89.6 \\
DriveFuture & 98.8 & 99.1 & 99.6 & \textbf{99.9} & 86.6 & 98.4 & 96.4 & \textbf{98.3} & 74.8 & 89.9 \\
CLOVER & \textbf{99.4} & 99.3 & 99.5 & 99.8 & 86.9 & \textbf{98.9} & 95.2 & 98.2 & 75.5 & 90.6 \\
\midrule
\textbf{\DAPR} (ours) & 98.3 & \textbf{99.5} & 99.6 & 99.7 & 88.3 & 98.3 & 96.5 & \textbf{98.3} & 85.2 & \textbf{91.1} \\
\bottomrule
\end{tabular}
}
\end{table*}

%% file: Sections/TABLE_NavHard.tex
\begin{table}[t]
\centering
\caption{Performance on the NAVSIM-v2 NavHard Two-Stage benchmark}
\label{tab:navhard_two_stage}
\resizebox{\linewidth}{!}{
\begin{tabular}{l c | c c c c c c c c c | c}
\toprule
Method & Stage & NC & DAC & DDC & TLC & EP & TTC & LK & HC & EC & EPDMS \\
\midrule
\multirow{2}{*}{RAP-DINO~\cite{RAP2026}} 
  & S1 & 97.1 & 94.4 & 98.8 & 99.8 & \textbf{83.9} & 96.9 & 94.7 & 96.4 & 66.2 & \multirow{2}{*}{39.6} \\
  & S2 & 83.2 & 83.9 & 87.4 & 98.0 & \textbf{86.9} & 80.4 & 52.3 & 95.2 & 52.4 & \\
\hline
\multirow{2}{*}{DrivoR~\cite{DrivoR2026}} 
  & S1 & 98.8 & 95.1 & 98.9 & \textbf{100} & 72.6 & 98.7 & 94.0 & \textbf{97.6} & 73.3 & \multirow{2}{*}{48.3} \\
  & S2 & 90.2 & \textbf{88.4} & 91.9 & 98.6 & 70.0 & 88.0 & 50.1 & \textbf{98.5} & \textbf{76.2} & \\
\hline
\multirow{2}{*}{CLOVER~\cite{CLOVER2026}} 
  & S1 & \textbf{99.4} & 98.0 & \textbf{99.9} & \textbf{100} & 75.7 & \textbf{98.9} & 94.4 & 97.1 & 56.0 & \multirow{2}{*}{48.3} \\
  & S2 & 89.8 & 88.2 & \textbf{93.2} & \textbf{99.0} & 74.2 & 87.7 & \textbf{52.6} & 97.0 & 57.3 & \\
\midrule
\multirow{2}{*}{\textbf{\DAPR} (ours)} 
  & S1 & 98.4 & \textbf{99.3} & 99.4 & 99.6 & 80.0 & 98.4 & \textbf{96.4} & 97.5 & 70.1 & \multirow{2}{*}{\textbf{48.5}} \\
  & S2 & \textbf{90.5} & 87.4 & 90.0 & 98.5 & 78.8 & \textbf{88.1} & 49.1 & 97.4 & 52.0 & \\
\bottomrule
\end{tabular}
}
\end{table}

%% file: Sections/Table_Ablations.tex
\begin{table}[t]
\centering
\caption{Module ablation analysis. The average displacement error (ADE) is reported for a 5-second future horizon.}
\label{tab:ablation}
\setlength{\tabcolsep}{4.0pt}
\renewcommand{\arraystretch}{0.95}

\begin{tabular}{@{}lccc@{}}
\toprule
Model & ADE ($m$)$\downarrow$ & PDMS$\uparrow$ & EPDMS$\uparrow$ \\
\midrule
w/o BEV co-train & 0.81 & 86.8 & 85.8 \\
IL               & \textbf{0.78} & 87.2 & 86.3 \\
+ RL w/o control & 1.02 & 90.7 & 89.2 \\
+ RL w control   & 1.01 & 91.4 & 89.7 \\
+ Refl. w/o RL          & 0.80 & 92.1 & 90.0 \\
+ RL + Refl.     & 1.03 & \textbf{94.0} & \textbf{91.1} \\
\bottomrule
\end{tabular}

\end{table}

% \end{tabular}

%% file: Sections/Table_Scaling.tex
\begin{table}[t]
\centering
\caption{Scaling analysis. We summarize IL training scaling with the number of data frames, RL training scaling with group size, and test-time scaling with the number of top-$K$ candidate tokens for reflection.}
\label{tab:scaling}
\setlength{\tabcolsep}{3.2pt}
\renewcommand{\arraystretch}{0.95}

% --- Top row: (a) and (b)
\begin{minipage}[t]{0.48\columnwidth}
\centering
\small
\begin{tabular}{@{}ccc@{}}
\multicolumn{3}{c}{(a) IL Training Scaling}\\[0.15em]
\toprule
Frames & ADE ($m$) $\downarrow$ & PDMS$\uparrow$ \\
\midrule
$2.8{\times}10^5$ & 1.10 & 80.3 \\
$5.6{\times}10^5$ & 0.93 & 84.5 \\
$8.4{\times}10^5$ & 0.85 & 86.5 \\
\textbf{$1.2{\times}10^6$} & \textbf{0.78} & \textbf{87.2} \\
\bottomrule
\end{tabular}
\end{minipage}
\hfill
\begin{minipage}[t]{0.48\columnwidth}
\centering
\small
\begin{tabular}{@{}lcc@{}}
\multicolumn{3}{c}{(b) RL Training Scaling}\\[0.15em]
\toprule
Group size & PDMS$\uparrow$ & Time$\downarrow$ \\
\midrule
$8$  & 90.7 & 1.00$\times$ \\
$16$ & 91.1  & 1.46$\times$ \\
$24$ & \textbf{91.4} & 1.87$\times$ \\
$32$ & 91.3  & 2.27$\times$ \\
\bottomrule
\end{tabular}
\end{minipage}

\vspace{0.5em}

% --- Bottom row: the previously commented table
\begin{minipage}[t]{0.70\columnwidth}
\centering
\small
\begin{tabular}{@{}lcc@{}}
\multicolumn{3}{c}{(c) Test-Time Scaling}\\[0.15em]
\toprule
Refl. Top-$K$ & PDMS$\uparrow$ & FPS$\uparrow$ \\
\midrule
1 (no refl.)   & 91.4 & \textbf{141} \\
16  & 93.8 & 90 \\
32  & \textbf{94.0} & 70  \\
64 & \textbf{94.0} & 52  \\
\bottomrule
\end{tabular}
\end{minipage}

\end{table}

%% file: Sections/TABLE_HUGSIM.tex
\begin{table}[t]
\centering
\caption{Evaluation on HUGSIM. Zero-shot generalization under road completion (RC) and HD-Score across difficulty levels: Easy (E), Medium (M), Hard (H), and Extreme (X).}
\label{tab:hugsim_eval}
\setlength{\tabcolsep}{2pt} % 压缩列间距，防止文字缩得太小
\resizebox{\linewidth}{!}{
\begin{tabular}{l | c c c c c | c c c c c}
\toprule
\multirow{2}{*}{Method} & \multicolumn{5}{c|}{RC$\uparrow$} & \multicolumn{5}{c}{HD-Score$\uparrow$} \\
\cmidrule(lr){2-6}\cmidrule(lr){7-11}
 & E & M & H & X & Avg. & E & M & H & X & Avg. \\
\midrule
UniAD~\cite{UniAD2023}   & 70.3 & 51.0 & \textbf{51.6} & 29.1 & 50.5 & 58.9 & 37.8 & \textbf{36.5} & 16.8  & 37.5 \\
DrivoR~\cite{DrivoR2026} & \textbf{92.7} & 39.9 & 47.6 & 34.0 & \textbf{53.6} & \textbf{84.0} & 21.5 & 30.4 & 15.5 & 37.8 \\
\midrule
\textbf{\DAPR (ours)} & 66.8 & \textbf{52.2} & 48.3 & \textbf{37.6} & 51.2 & 60.7 & \textbf{38.0} & 34.1 & \textbf{22.1} & \textbf{38.7} \\
\bottomrule
\end{tabular}
}
\end{table}

%% file: Sections/06_conclusion.tex
We presented \DAPR, which elevates autoregressive planning from supervised sequence prediction to a closed-loop driving policy. By unifying BEV representation learning, metric-aligned reinforcement learning, and token-level reflection within a discrete action-token formulation, \DAPR enables consistent optimization across training and inference toward closed-loop objectives. Experiments on NAVSIM demonstrate strong closed-loop performance with a compact model, particularly under the more interaction-aware EPDMS benchmark. These results suggest that discrete-token autoregressive policies provide a scalable and effective paradigm for aligning learning-based planners with real-world driving objectives.

\textbf{Limitations and Future Work.}
While \DAPR achieves strong performance, it relies on structured BEV representations for scene encoding and test-time reflection, which may reach their limits in complex or long-tail driving scenarios that demand high-level semantic reasoning. In future work, we aim to explore more abstract and higher-level scene representations to further extend the generalizability of autoregressive planning across extreme edge cases.

%% file: references.bib
@article{Transfuser2023,
  author  = {Chitta, Kashyap and Prakash, Aditya and Jaeger, Bernhard and Yu, Zehao and Renz, Katrin and Geiger, Andreas},
  title   = {{TransFuser}: Imitation with Transformer-Based Sensor Fusion for Autonomous Driving},
  journal = {IEEE Transactions on Pattern Analysis and Machine Intelligence},
  year    = {2023},
  volume  = {45},
  number  = {11},
  pages   = {12878--12895},
  doi     = {},
  url     = {}
}

@article{WaymoTechReport2025,
  author  = {Baniodeh, Mustafa and Goel, Kratarth and Ettinger, Scott and Fuertes, Carlos and Seff, Ari and Shen, Tim and Gulino, Cole and Yang, Chenjie and Jerfel, Ghassen and Choe, Dokook and Wang, Rui and Kallem, Vinutha and Casas, Sergio and Al-Rfou, Rami and Sapp, Benjamin and Anguelov, Dragomir},
  title   = {Scaling Laws of Motion Forecasting and Planning -- A Technical Report},
  journal = {arXiv preprint arXiv:2506.08228},
  year    = {2025},
  volume  = {},
  number  = {},
  pages   = {},
  doi     = {},
  url     = {}
}

@inproceedings{ScalingLawsEndtoEnd2025,
  author    = {Naumann, Alexander and Gu, Xunjiang and Dimlioglu, Tolga and Bojarski, Mariusz and Degirmenci, Alperen and Popov, Alexander and Bisla, Devansh and Pavone, Marco and Muller, Urs and Ivanovic, Boris},
  title     = {Data Scaling Laws for End-to-End Autonomous Driving},
  booktitle = {2025 IEEE/CVF Conference on Computer Vision and Pattern Recognition Workshops (CVPRW)},
  year      = {2025},
  pages     = {2562--2573},
  doi       = {},
  url       = {}
}

@article{NuPlan2021,
  author  = {Caesar, Holger and Kabzan, Juraj and Tan, Kok Seang and Fong, Whye Kit and Wolff, Eric M. and Lang, Alex and Fletcher, Luke and Beijbom, Oscar and Omari, Sammy},
  title   = {{nuPlan}: A Closed-Loop ML-Based Planning Benchmark for Autonomous Vehicles},
  journal = {arXiv preprint arXiv:2106.11810},
  year    = {2021},
  volume  = {},
  number  = {},
  pages   = {},
  doi     = {},
  url     = {}
}

@inproceedings{NAVSIM2024NeurIPS,
  author    = {Dauner, Daniel and Hallgarten, Marcel and Li, Tianyu and Weng, Xinshuo and Huang, Zhiyu and Yang, Zetong and Li, Hongyang and Gilitschenski, Igor and Ivanovic, Boris and Pavone, Marco and Geiger, Andreas and Chitta, Kashyap},
  title     = {{NAVSIM}: Data-Driven Non-Reactive Autonomous Vehicle Simulation and Benchmarking},
  booktitle = {Advances in Neural Information Processing Systems (NeurIPS)},
  year      = {2024},
  pages     = {},
  volume    = {37},
  doi       = {},
  url       = {}
}

@article{Rethinking2023,
  author  = {Zhai, Jiang-Tian and Feng, Ze and Du, Jinhao and Mao, Yongqiang and Liu, Jiang-Jiang and Tan, Zichang and Zhang, Yifu and Ye, Xiaoqing and Wang, Jingdong},
  title   = {Rethinking the Open-Loop Evaluation of End-to-End Autonomous Driving in {nuScenes}},
  journal = {arXiv preprint arXiv:2305.10430},
  year    = {2023},
  volume  = {},
  number  = {},
  pages   = {},
  doi     = {},
  url     = {}
}

@inproceedings{ChauffeurNet2019,
  author    = {Bansal, Mayank and Krizhevsky, Alex and Ogale, Abhijit},
  title     = {ChauffeurNet: Learning to Drive by Imitating the Best and Synthesizing the Worst},
  booktitle = {Proceedings of Robotics: Science and Systems (RSS)},
  year      = {2019},
  volume  = {},
  number  = {},
  pages   = {},
  doi     = {},
  url     = {}
}

@inproceedings{Dagger2011,
  author    = {Ross, Stephane and Gordon, Geoffrey and Bagnell, Drew},
  title     = {A Reduction of Imitation Learning and Structured Prediction to No-Regret Online Learning},
  booktitle = {Proceedings of the Fourteenth International Conference on Artificial Intelligence and Statistics (AISTATS)},
  year      = {2011},
  pages     = {627--635},
  volume    = {15},
  series    = {Proceedings of Machine Learning Research},
  publisher = {PMLR},
  doi       = {},
  url       = {}
}

@article{Scalinglaw2020Kaplan,
  author  = {Kaplan, Jared and McCandlish, Sam and Henighan, Tom and Brown, Tom B. and Chess, Benjamin and Child, Rewon and Gray, Scott and Radford, Alec and Wu, Jeffrey and Amodei, Dario},
  title   = {Scaling Laws for Neural Language Models},
  journal = {arXiv preprint arXiv:2001.08361},
  year    = {2020},
  volume  = {},
  number  = {},
  pages   = {},
  doi     = {},
  url     = {}
}

@inproceedings{Scalinglaw2020Brown,
  author    = {Brown, Tom B. and others},
  title     = {Language Models are Few-Shot Learners},
  booktitle = {Advances in Neural Information Processing Systems (NeurIPS)},
  year      = {2020},
  pages     = {1877--1901},
  volume    = {33},
  doi       = {},
  url       = {}
}

@inproceedings{DecisionTransforme2021,
  author    = {Chen, Lili and Lu, Kevin and Rajeswaran, Aravind and Lee, Kimin and Grover, Aditya and Laskin, Misha and Abbeel, Pieter and Srinivas, Aravind and Mordatch, Igor},
  title     = {Decision Transformer: Reinforcement Learning via Sequence Modeling},
  booktitle = {Advances in Neural Information Processing Systems (NeurIPS)},
  year      = {2021},
  pages     = {15084--15097},
  volume    = {34},
  doi       = {},
  url       = {}
}

@article{DAP2026,
  author  = {Ye, Bowen and Zhang, Bin and Zhao, Hang},
  title   = {{DAP}: A Discrete-Token Autoregressive Planner for Autonomous Driving},
  journal = {arXiv preprint arXiv:2511.13306},
  year    = {2026},
  volume  = {},
  number  = {},
  pages   = {},
  doi     = {},
  url     = {}
}

@inproceedings{Reflexion2023,
  author    = {Shinn, Noah and Cassano, Federico and Gopinath, Ashwin and Narasimhan, Karthik and Yao, Shunyu},
  title     = {Reflexion: Language Agents with Verbal Reinforcement Learning},
  booktitle = {Advances in Neural Information Processing Systems (NeurIPS)},
  year      = {2023},
  pages     = {},
  volume    = {36},
  doi       = {},
  url       = {}
}

@article{DeepSeekMath2024,
  author  = {Shao, Zhihong and Wang, Peiyi and Zhu, Qihao and others},
  title   = {{DeepSeekMath}: Pushing the Limits of Mathematical Reasoning in Open Language Models},
  journal = {arXiv preprint arXiv:2402.03300},
  year    = {2024},
  volume  = {},
  number  = {},
  pages   = {},
  doi     = {},
  url     = {}
}

@inproceedings{UniAD2023,
  author    = {Hu, Yihan and Yang, Jiazhi and Chen, Li and Li, Keyu and Sima, Chonghao and Zhu, Xizhou and Chai, Siqi and Du, Senyao and Lin, Tianwei and Wang, Wenhai and Lu, Lewei and Jia, Xiaosong and Liu, Qiang and Dai, Jifeng and Qiao, Yu and Li, Hongyang},
  title     = {Planning-Oriented Autonomous Driving},
  booktitle = {2023 IEEE/CVF Conference on Computer Vision and Pattern Recognition (CVPR)},
  year      = {2023},
  pages     = {17853--17862},
  doi       = {},
  url       = {}
}

@inproceedings{VAD2023,
  author    = {Jiang, Bo and Chen, Shaoyu and Xu, Qing and Liao, Bencheng and Chen, Jiajie and Zhou, Helong and Zhang, Qian and Liu, Wenyu and Huang, Chang and Wang, Xinggang},
  title     = {{VAD}: Vectorized Scene Representation for Efficient Autonomous Driving},
  booktitle = {Proceedings of the IEEE/CVF International Conference on Computer Vision (ICCV)},
  year      = {2023},
  pages     = {8340--8350},
  doi       = {},
  url       = {}
}

@inproceedings{CTG2023,
  author    = {Zhong, Ziyuan and Rempe, Davis and Xu, Danfei and Chen, Yuxiao and Veer, Sushant and Che, Tong and Ray, Baishakhi and Pavone, Marco},
  title     = {Guided Conditional Diffusion for Controllable Traffic Simulation},
  booktitle = {2023 IEEE International Conference on Robotics and Automation (ICRA)},
  year      = {2023},
  pages     = {3560--3566},
  doi       = {},
  url       = {}
}

@inproceedings{DiffusionPlanning2025,
  author    = {Zheng, Yinan and Liang, Ruiming and Zheng, Kexin and Zheng, Jinliang and Mao, Liyuan and Li, Jianxiong and Gu, Weihao and Ai, Rui and Li, Shengbo and Zhan, Xianyuan and Liu, Jingjing},
  title     = {Diffusion-Based Planning for Autonomous Driving with Flexible Guidance},
  booktitle = {International Conference on Learning Representations (ICLR)},
  year      = {2025},
  pages     = {37207--37227},
  doi       = {},
  url       = {}
}

@inproceedings{DiffusionDrive2025,
  author    = {Liao, Bencheng and Chen, Shaoyu and Yin, Haoran and Jiang, Bo and Wang, Cheng and Yan, Sixu and Zhang, Xinbang and Li, Xiangyu and Zhang, Ying and Zhang, Qian and Wang, Xinggang},
  title     = {DiffusionDrive: Truncated Diffusion Model for End-to-End Autonomous Driving},
  booktitle = {Proceedings of the IEEE/CVF Conference on Computer Vision and Pattern Recognition (CVPR)},
  year      = {2025},
  pages     = {12037--12047},
  doi       = {},
  url       = {}
}

@inproceedings{FlowDriving2025,
  author    = {Tan, Tianyi and Zheng, Yinan and Liang, Ruiming and Wang, Zexu and Zheng, Kexin and Zheng, Jinliang and Li, Jianxiong and Zhan, Xianyuan and Liu, Jingjing},
  title     = {Flow Matching-Based Autonomous Driving Planning with Advanced Interactive Behavior Modeling},
  booktitle = {Advances in Neural Information Processing Systems (NeurIPS)},
  year      = {2025},
  pages     = {38310--38335},
  volume    = {38},
  doi       = {},
  url       = {}
}

@article{HydraMDP2024,
  author  = {Li, Zhenxin and Li, Kailin and Wang, Shihao and Lan, Shiyi and Yu, Zhiding and Ji, Yishen and Li, Zhiqi and Zhu, Ziyue and Kautz, Jan and Wu, Zuxuan and Jiang, Yu-Gang and {\'A}lvarez, Jos{\'e} M.},
  title   = {Hydra-MDP: End-to-End Multimodal Planning with Multi-Target Hydra-Distillation},
  journal = {arXiv preprint arXiv:2406.06978},
  year    = {2024},
  volume  = {},
  number  = {},
  pages   = {},
  doi     = {},
  url     = {}
}

@article{HydraMDP2025,
  author  = {Li, Zhenxin and others},
  title   = {Hydra-MDP++: Advancing End-to-End Driving via Expert-Guided Hydra-Distillation},
  journal = {arXiv preprint arXiv:2503.12820},
  year    = {2025},
  volume  = {},
  number  = {},
  pages   = {},
  doi     = {},
  url     = {}
}

@inproceedings{DriveSuprim2026,
  author    = {Yao, Wenhao and Li, Zhenxin and Lan, Shiyi and Wang, Zi and Sun, Xinglong and {\'A}lvarez, Jos{\'e} M. and Wu, Zuxuan},
  title     = {DriveSuprim: Towards Precise Trajectory Selection for End-to-End Planning},
  booktitle = {Proceedings of the AAAI Conference on Artificial Intelligence},
  year      = {2026},
  volume    = {40},
  pages     = {11910--11918},
  doi       = {},
  url     = {}
}

@inproceedings{MotionLM2023,
  author    = {Seff, Ari and Cera, Brian and Chen, Dian and Ng, Mason and Zhou, Aurick and Nayakanti, Nigamaa and Refaat, Khaled S. and Sapp, Benjamin},
  title     = {{MotionLM}: Multi-Agent Motion Forecasting as Language Modeling},
  booktitle = {Proceedings of the IEEE/CVF International Conference on Computer Vision (ICCV)},
  year      = {2023},
  pages     = {8489--8499},
  doi       = {},
  url       = {}
}

@inproceedings{AutoVLA2025,
  author    = {Zhou, Zewei and Cai, Tianhui and Zhao, Seth Z. and Zhang, Yun and Huang, Zhiyu and Zhou, Bolei and Ma, Jiaqi},
  title     = {{AutoVLA}: A Vision-Language-Action Model for End-to-End Autonomous Driving with Adaptive Reasoning and Reinforcement Fine-Tuning},
  booktitle = {Advances in Neural Information Processing Systems (NeurIPS)},
  year      = {2025},
  volume  = {},
  number  = {},
  pages   = {},
  doi     = {},
  url     = {}
}

@inproceedings{DriveVLA-W02026,
  author    = {Li, Yingyan and Shang, Shuyao and Liu, Weisong and Zhan, Bing and Wang, Haochen and Wang, Yuqi and Chen, Yuntao and Wang, Xiaoman and An, Yasong and Tang, Chufeng and Hou, Lu and Fan, Lue and Zhang, Zhaoxiang},
  title     = {DriveVLA-W0: World Models Amplify Data Scaling Law in Autonomous Driving},
  booktitle = {International Conference on Learning Representations (ICLR)},
  year      = {2026},
  volume  = {},
  number  = {},
  pages   = {},
  doi     = {},
  url     = {}
}

@inproceedings{NuPlan2024,
  author    = {Karnchanachari, Napat and Geromichalos, Dimitris and Tan, Kok Seang and Li, Nanxiang and Eriksen, Christopher and Yaghoubi, Shakiba and Mehdipour, Noushin and Bernasconi, Gianmarco and Fong, Whye Kit and Guo, Yiluan and Caesar, Holger},
  title     = {Towards Learning-Based Planning: The {nuPlan} Benchmark for Real-World Autonomous Driving},
  booktitle = {2024 IEEE International Conference on Robotics and Automation (ICRA)},
  year      = {2024},
  pages     = {629--636},
  doi       = {},
  url       = {}
}

@inproceedings{NAVSIM2025CORL,
  author    = {Cao, Wei and Hallgarten, Marcel and Li, Tianyu and Dauner, Daniel and Gu, Xunjiang and Wang, Caojun and Miron, Yakov and Aiello, Marco and Li, Hongyang and Gilitschenski, Igor and Ivanovic, Boris and Pavone, Marco and Geiger, Andreas and Chitta, Kashyap},
  title     = {Pseudo-Simulation for Autonomous Driving},
  booktitle = {Conference on Robot Learning (CoRL)},
  year      = {2025},
  pages     = {},
  doi       = {},
  url       = {}
}

@inproceedings{SAC2018,
  author    = {Haarnoja, Tuomas and Zhou, Aurick and Abbeel, Pieter and Levine, Sergey},
  title     = {Soft Actor-Critic: Off-Policy Maximum Entropy Deep Reinforcement Learning with a Stochastic Actor},
  booktitle = {Proceedings of the 35th International Conference on Machine Learning (ICML)},
  year      = {2018},
  pages     = {1861--1870},
  volume    = {80},
  series    = {Proceedings of Machine Learning Research},
  publisher = {PMLR},
  doi       = {},
  url       = {}
}

@inproceedings{SAC-BC2023,
  author    = {Lu, Yiren and Fu, Justin and Tucker, George and Pan, Xinlei and Bronstein, Eli and Roelofs, Rebecca and Sapp, Benjamin and White, Brandyn and Faust, Aleksandra and Whiteson, Shimon and Anguelov, Dragomir and Levine, Sergey},
  title     = {Imitation Is Not Enough: Robustifying Imitation with Reinforcement Learning for Challenging Driving Scenarios},
  booktitle = {2023 IEEE/RSJ International Conference on Intelligent Robots and Systems (IROS)},
  year      = {2023},
  pages     = {7553--7560},
  doi       = {},
  url       = {}
}

@inproceedings{HsO-VP,
  author    = {Li, Zenan and Nie, Fan and Sun, Qiao and Da, Fang and Zhao, Hang},
  title     = {Boosting Offline Reinforcement Learning for Autonomous Driving with Hierarchical Latent Skills},
  booktitle = {2024 IEEE International Conference on Robotics and Automation (ICRA)},
  year      = {2024},
  pages     = {18362--18369},
  doi       = {},
  url       = {}
}

@inproceedings{CQL2020,
  author    = {Kumar, Aviral and Zhou, Aurick and Tucker, George and Levine, Sergey},
  title     = {Conservative Q-Learning for Offline Reinforcement Learning},
  booktitle = {Advances in Neural Information Processing Systems (NeurIPS)},
  year      = {2020},
  pages     = {1179--1191},
  volume    = {33},
  doi       = {},
  url       = {}
}

@article{CaRL2025,
  author  = {Jaeger, Bernhard and Dauner, Daniel and Bei{\ss}wenger, Jens and Gerstenecker, Simon and Chitta, Kashyap and Geiger, Andreas},
  title   = {{CaRL}: Learning Scalable Planning Policies with Simple Rewards},
  journal = {arXiv preprint arXiv:2504.17838},
  year    = {2025},
  volume  = {},
  number  = {},
  pages   = {},
  doi     = {},
  url     = {}
}

@inproceedings{MotionDiffuser2023,
  author    = {Jiang, Chiyu Max and Cornman, Andre and Park, Cheolho and Sapp, Ben and Zhou, Yin and Anguelov, Dragomir},
  title     = {MotionDiffuser: Controllable Multi-Agent Motion Prediction Using Diffusion},
  booktitle = {Proceedings of the IEEE/CVF Conference on Computer Vision and Pattern Recognition (CVPR)},
  year      = {2023},
  pages     = {8126--8135},
  doi       = {},
  url       = {}
}

@article{PLUTO2024,
  author  = {Cheng, Jie and Chen, Yingbing and Chen, Qifeng},
  title   = {{PLUTO}: Pushing the Limit of Imitation Learning-Based Planning for Autonomous Driving},
  journal = {arXiv preprint arXiv:2404.14327},
  year    = {2024},
  volume  = {},
  number  = {},
  pages   = {},
  doi     = {},
  url     = {}
}

@article{CLOVER2026,
  author  = {Ang, Sining and Yang, Yuguang and Chen, Canyu and Wang, Yan},
  title   = {{CLOVER}: Closed-Loop Value Estimation and Ranking for End-to-End Autonomous Driving Planning},
  journal = {arXiv preprint arXiv:2605.15120},
  year    = {2026},
  volume  = {},
  number  = {},
  pages   = {},
  doi     = {},
  url     = {}
}

@inproceedings{SafetyNet2022,
  author    = {Vitelli, Matt and Chang, Yan and Ye, Yawei and Ferreira, Ana and Wo{\l}czyk, Maciej and Osi{\'n}ski, B{\l}a{\.{z}}ej and Niendorf, Moritz and Grimmett, Hugo and Huang, Qiangui and Jain, Ashesh and Ondruska, Peter},
  title     = {SafetyNet: Safe Planning for Real-World Self-Driving Vehicles Using Machine-Learned Policies},
  booktitle = {2022 IEEE International Conference on Robotics and Automation (ICRA)},
  year      = {2022},
  pages     = {897--904},
  doi       = {},
  url       = {}
}

@inproceedings{CarPlanner2025,
  author    = {Zhang, Dongkun and Liang, Jiaming and Guo, Ke and Lu, Sha and Wang, Qi and Xiong, Rong and Miao, Zhenwei and Wang, Yue},
  title     = {CarPlanner: Consistent Auto-Regressive Trajectory Planning for Large-Scale Reinforcement Learning in Autonomous Driving},
  booktitle = {Proceedings of the IEEE/CVF Conference on Computer Vision and Pattern Recognition (CVPR)},
  year      = {2025},
  pages     = {17239--17248},
  doi       = {},
  url       = {}
}

@article{CorridorDrive2025,
  author  = {Zhang, Zhiwei and Yang, Ruichen and Wu, Ke and Xu, Zijun and Liu, Jingchu and Mu, Lisen and Gan, Zhongxue and Ding, Wenchao},
  title   = {Drive in Corridors: Enhancing the Safety of End-to-End Autonomous Driving via Corridor Learning and Planning},
  journal = {arXiv preprint arXiv:2504.07507},
  year    = {2025},
  volume  = {},
  number  = {},
  pages   = {},
  doi     = {},
  url     = {}
}

@article{DiffAD2025,
  author  = {Wang, Tao and Zhang, Cong and Qu, Xingguang and Li, Kun and Liu, Weiwei and Huang, Chang},
  title   = {{DiffAD}: A Unified Diffusion Modeling Approach for Autonomous Driving},
  journal = {arXiv preprint arXiv:2503.12170},
  year    = {2025},
  volume  = {},
  number  = {},
  pages   = {},
  doi     = {},
  url     = {}
}

@inproceedings{ReflectiveVLA2026,
  author    = {Li, Pengxiang and Zheng, Yinan and Wang, Yue and Wang, Huimin and Zhao, Hang and Liu, Jingjing and Zhan, Xianyuan and Zhan, Kun and Lang, Xianpeng},
  title     = {Discrete Diffusion for Reflective Vision-Language-Action Models in Autonomous Driving},
  booktitle = {International Conference on Learning Representations (ICLR)},
  year      = {2026},
  volume  = {},
  number  = {},
  pages   = {},
  doi     = {},
  url     = {}
}

@inproceedings{Reflection-Window2025,
  author    = {Tang, Zeyu and Chen, Zhenhao and Song, Xiangchen and Li, Loka and Deng, Yunlong and Shen, Yifan and Chen, Guangyi and Spirtes, Peter and Zhang, Kun},
  title     = {Reflection-Window Decoding: Text Generation with Selective Refinement},
  booktitle = {Proceedings of the 42nd International Conference on Machine Learning (ICML)},
  year      = {2025},
  pages     = {58739--58764},
  volume    = {267},
  series    = {Proceedings of Machine Learning Research},
  publisher = {PMLR},
  doi       = {},
  url       = {}
}

@article{CorrectionPlanner2026,
  author  = {Guo, Yihong and Wang, Jiacheng and Zhang, Ming and Liu, Jingyi and Chen, Long},
  title   = {CorrectionPlanner: Self-Correction Planner with Reinforcement Learning in Autonomous Driving},
  journal = {arXiv preprint arXiv:2603.15771},
  year    = {2026},
  volume  = {},
  number  = {},
  pages   = {},
  doi     = {},
  url     = {}
}

@inproceedings{VQVAE2017,
  author    = {van den Oord, Aaron and Vinyals, Oriol and Kavukcuoglu, Koray},
  title     = {Neural Discrete Representation Learning},
  booktitle = {Advances in Neural Information Processing Systems (NeurIPS)},
  year      = {2017},
  pages     = {6306--6315},
  volume    = {30},
  doi       = {},
  url       = {}
}

@article{RSS2017,
  author  = {Shalev-Shwartz, Shai and Shammah, Shaked and Shashua, Amnon},
  title   = {On a Formal Model of Safe and Scalable Self-Driving Cars},
  journal = {arXiv preprint arXiv:1708.06374},
  year    = {2017},
  volume  = {},
  number  = {},
  pages   = {},
  doi     = {},
  url     = {}
}

@article{BEVDet4D2022,
  author  = {Huang, Junjie and Huang, Guan},
  title   = {{BEVDet4D}: Exploit Temporal Cues in Multi-Camera 3D Object Detection},
  journal = {arXiv preprint arXiv:2203.17054},
  year    = {2022},
  volume  = {},
  number  = {},
  pages   = {},
  doi     = {},
  url     = {}
}

@article{DINOv32025,
  author  = {Sim{\'{e}}oni, Oriane and Vo, Huy V. and Gidaris, Spyros and Caron, Mathilde and Assran, Mahmoud and Couairon, Guillaume and Shleifer, Sam and El-Nouby, Alaaeldin and Misra, Ishan and Verbeek, Jakob and others},
  title   = {{DINOv3}},
  journal = {arXiv preprint arXiv:2508.10104},
  year    = {2025},
  volume  = {},
  number  = {},
  pages   = {},
  doi     = {},
  url     = {}
}

@inproceedings{MeanFuser2026,
  author    = {Wang, Junli and Zheng, Yinan and Liu, Xueyi and Xing, Zebin and Li, Pengfei and Li, Guang and Ma, Kun and Chen, Guang and Ye, Hangjun and Xia, Zhongpu and Chen, Long and Zhang, Qichao},
  title     = {MeanFuser: Fast One-Step Multi-Modal Trajectory Generation and Adaptive Reconstruction via MeanFlow for End-to-End Autonomous Driving},
  booktitle = {2026 IEEE/CVF Conference on Computer Vision and Pattern Recognition (CVPR)},
  year      = {2026},
  volume  = {},
  number  = {},
  pages   = {},
  doi     = {},
  url     = {}
}

@inproceedings{VADv22026,
  author    = {Chen, Shaoyu and Jiang, Bo and Gao, Hao and Liao, Bencheng and Xu, Qing and Zhang, Qian and Huang, Chang and Liu, Wenyu and Wang, Xinggang},
  title     = {{VADv2}: End-to-End Vectorized Autonomous Driving via Probabilistic Planning},
  booktitle = {The Tenth International Conference on Learning Representations (ICLR)},
  year      = {2026},
  pages     = {},
  doi       = {},
  url       = {}
}

@article{DVGT2026,
  author  = {Zuo, Sicheng and Xie, Zixun and Zheng, Wenzhao and Xu, Shaoqing and Li, Fang and Li, Hanbing and Chen, Long and Yang, Zhi-Xin and Lu, Jiwen},
  title   = {{DVGT}-2: Vision-Geometry-Action Model for Autonomous Driving at Scale},
  journal = {arXiv preprint arXiv:2604.00813},
  year    = {2026},
  volume  = {},
  number  = {},
  pages   = {},
  doi     = {},
  url     = {}
}

@article{DriveFuture2026,
  author  = {Hong, Yufeng and Zhou, Xiaotian and Li, Yingyan and Zhou, Xiangpo and Liu, Lin and Luo, Yadan and Xu, Shaoqing and Yang, Lei and Song, Ziying},
  title   = {DriveFuture: Future-Aware Latent World Models for Autonomous Driving},
  journal = {arXiv preprint arXiv:2605.09701},
  year    = {2026},
  volume  = {},
  number  = {},
  pages   = {},
  doi     = {},
  url     = {}
}

@article{Diffusiondrivev22025,
  author  = {Zou, Jialv and Chen, Shaoyu and Liao, Bencheng and Zheng, Zhiyu and Song, Yuehao and Zhang, Lefei and Zhang, Qian and Liu, Wenyu and Wang, Xinggang},
  title   = {{DiffusionDriveV2}: Reinforcement Learning-Constrained Truncated Diffusion Modeling in End-to-End Autonomous Driving},
  journal = {arXiv preprint arXiv:2512.07745},
  year    = {2025},
  volume  = {},
  number  = {},
  pages   = {},
  doi     = {},
  url     = {}
}

@inproceedings{DriveWorld-VLA2026,
  author    = {Liu, Lin and Song, Ziying and Jia, Caiyan and Ye, Hangjun and Hao, Xiaoshuai and Chen, Long},
  title     = {DriveWorld-VLA: Unified Latent-Space World Modeling with Vision-Language-Action for Autonomous Driving},
  booktitle = {Proceedings of the 43rd International Conference on Machine Learning (ICML)},
  year      = {2026},
  volume  = {},
  number  = {},
  pages   = {},
  doi     = {},
  url     = {}
}

@inproceedings{RAP2026,
  author    = {Feng, Lan and Gao, Yang and Zablocki, Eloi and Li, Quanyi and Li, Wuyang and Liu, Sichao and Cord, Matthieu and Alahi, Alexandre},
  title     = {{RAP}: 3D Rasterization Augmented End-to-End Planning},
  booktitle = {International Conference on Learning Representations (ICLR)},
  year      = {2026},
  volume  = {},
  number  = {},
  pages   = {},
  doi     = {},
  url     = {}
}

@InProceedings{DrivoR2026,
    author    = {Kirby, Ellington and Boulch, Alexandre and Xu, Yihong and Yin, Yuan and Puy, Gilles and Zablocki, \'Eloi and Bursuc, Andrei and Gidaris, Spyros and Marlet, Renaud and Bartoccioni, Florent and Cao, Anh-Quan and Samet, Nermin and VU, Tuan-Hung and Cord, Matthieu},
    title     = {Driving on Registers},
    booktitle = {Proceedings of the IEEE/CVF Conference on Computer Vision and Pattern Recognition (CVPR)},
    year      = {2026},
    pages     = {},
    doi       = {},
    url       = {}
}

@article{HUGSIM2026,
  author      = {Zhou, Hongyu and Lin, Yilun and Chen, Xiaofei and Yang, Zhenpei and Sun, Jianping and Dai, Dengxin and Shen, Yujun and tian, qi and Li, Hongsheng and He, Xiaofei},
  title       = {HUGSIM: A Real-Time, Photo-Realistic and Closed-Loop Simulator for Autonomous Driving},
  journal    =  {IEEE Transactions on Pattern Analysis and Machine Intelligence},
  year       =  {2026},
  publisher  =  {IEEE}
}
